\documentclass[letterpaper]{article}

\usepackage{aaai2027}
\usepackage[hyphens]{url}
\usepackage{graphicx}
\usepackage{natbib}
\usepackage{caption}
\usepackage{amsmath}
\usepackage{amssymb}
\usepackage{booktabs}
\newcommand{\method}{Drift-JEPA}
\newcommand{\jepawm}{JEPA-WM}
\colorlet{Yin}{black}
\colorlet{YinBlue}{black}
\newcommand{\yin}[1]{\textcolor{Yin}{#1}}

\newcommand{\meanstd}[2]{#1_{\pm #2}}
\newcommand{\bestmeanstd}[2]{\mathbf{#1}_{\mathbf{\pm #2}}}

\title{Drift-JEPA: Drift-Aware Joint-Embedding Predictive World Models
for Long-Horizon Visual Planning}

\author{
    Menghao Yin\textsuperscript{\rm 1}\equalcontrib,
    Jiaju Yin\textsuperscript{\rm 1}\equalcontrib,
    Ke Zhang\textsuperscript{\rm 1},
    Kangye Ji\textsuperscript{\rm 2},\\
    Zhenhui Zhang\textsuperscript{\rm 1},
    Taoguang Dai\textsuperscript{\rm 1},
    Xiyue Dong\textsuperscript{\rm 1},
    Renjing Xu\textsuperscript{\rm 1}\corresponding
}
\affiliations{
    \textsuperscript{\rm 1}The Hong Kong University of Science and Technology (Guangzhou)\\
    \textsuperscript{\rm 2}Tsinghua University
}

\begin{document}
\maketitle

\begin{abstract}
Action-conditioned latent world models enable visual planning without pixel
reconstruction, but their long-horizon predictions suffer from a mismatch
between training and autoregressive inference. The predictor is trained on clean
encoder features and must then consume its own increasingly drifted predictions
during planning. This mismatch causes errors to accumulate throughout
autoregressive rollouts, preventing accurate prediction of distant future
states. To address this problem, we present Drift-JEPA, a drift-aware latent
world model for robust long-horizon prediction. Drift-JEPA combines a drift
experience pool that captures model-specific self-conditioning drift with a
drift risk estimator that identifies state-dependent vulnerabilities from the
current context and actions. The recovery training built on these two components
further teaches the predictor to forecast future states from observations
affected by autoregressive drift, thereby reducing cumulative error during
long-horizon autoregressive inference and improving future-prediction accuracy.
As a result, Drift-JEPA substantially improves inference-time planning success
across six goal-conditioned navigation and
manipulation tasks while retaining the same planner and adding no inference-time
module.
\end{abstract}

\section{Introduction}
\label{sec:introduction}

World models enable an agent to evaluate candidate actions in an internal
``imagination space'' before acting in the environment
\citep{ha2018worldmodels,hafner2019planet}. Conventional approaches often learn
this space by reconstructing or predicting pixels
\citep{hafner2019dream,chua2018pets,hafner2023dreamerv3}, but high-dimensional visual
reconstruction is expensive and can devote capacity to appearance details that
are irrelevant to control. Reconstruction-free latent world models instead
predict compact visual representations. In a typical joint-embedding predictive
architecture, a visual encoder maps each observation to patch tokens, an
action-conditioned predictor forecasts their evolution, and a planner searches
for actions whose predicted terminal state approaches an encoded visual goal.
This interface has proved effective for reward-free, goal-conditioned planning
\citep{zhou2024dino,assran2025vjepa2,sobal2025pldm,terver2026drives}.

\begin{figure}[t]
\centering
\includegraphics[width=0.98\columnwidth]{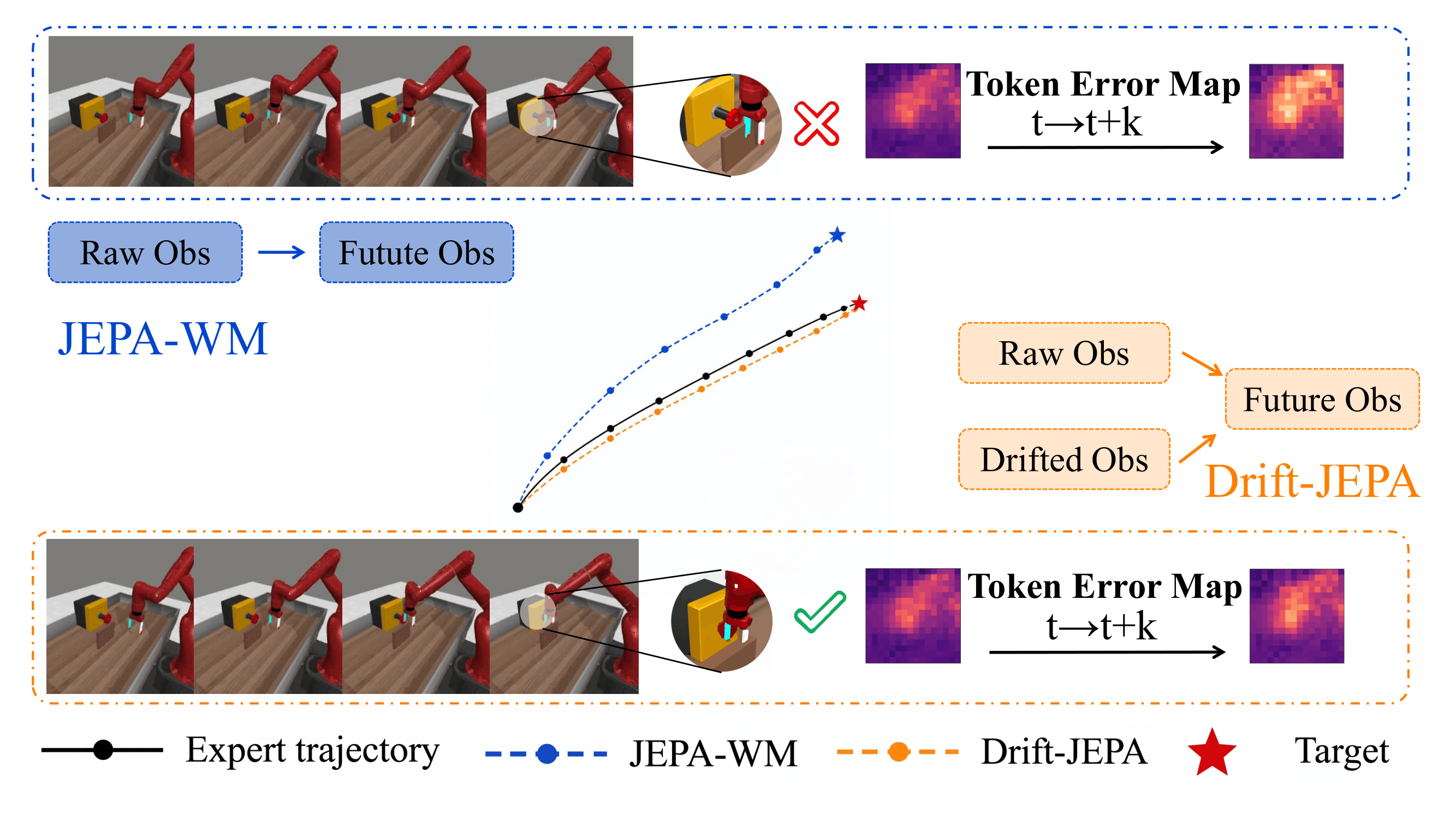}
\caption{Difference between \method{} and DINO/\jepawm{}. With the additional
learnable drift risk estimator module, \method{} can more easily predict
accurate future states.}
\label{fig:effect_comparison}
\end{figure}

Its effectiveness, however, depends on the reliability of autoregressive latent
rollouts. During training, the predictor usually receives clean features
produced by the encoder. During planning, only the initial context is encoded.
Each subsequent prediction becomes the input to the next step. Even a small early
error therefore changes the input distribution of every later prediction and
can be recursively amplified as the rollout leaves the encoder manifold
\yin{(Figure~\ref{fig:effect_comparison})}. This
failure is especially consequential for planning. \yin{The cross-entropy method
(CEM)} \citep{chua2018pets} compares many candidate
action sequences using their imagined terminal states, so candidate-dependent
drift can reverse their ranking even when one-step prediction error is low.
\yin{This displacement is not uniform. Error concentrates on the tokens
carrying the robot, the manipulated object, and task-relevant obstacles,
making drift horizon-dependent, spatially localized, and directional in feature
space (Figure~\ref{fig:token_error_map}).}

\yin{Existing remedies broaden the training input distribution by mixing
generated inputs, training across imagined transitions, or perturbing latent
states and actions
\citep{bengio2015scheduled,hafner2019dream,talvitie2017selfcorrecting,parthasarathy2025closing,sun2026vggtworld}.
None of them characterizes the structured error that a particular predictor
develops after a long rollout. Short imagined rollouts end before the failing
tokens emerge, generic perturbations match neither the locations nor the
feature-space directions of empirical drift, and differentiating through long
rollouts pays a cost that grows with the horizon. An effective corruption
distribution should instead be measured, localized, and directional.}

\begin{figure*}[t]
\centering
\includegraphics[width=0.736\textwidth]{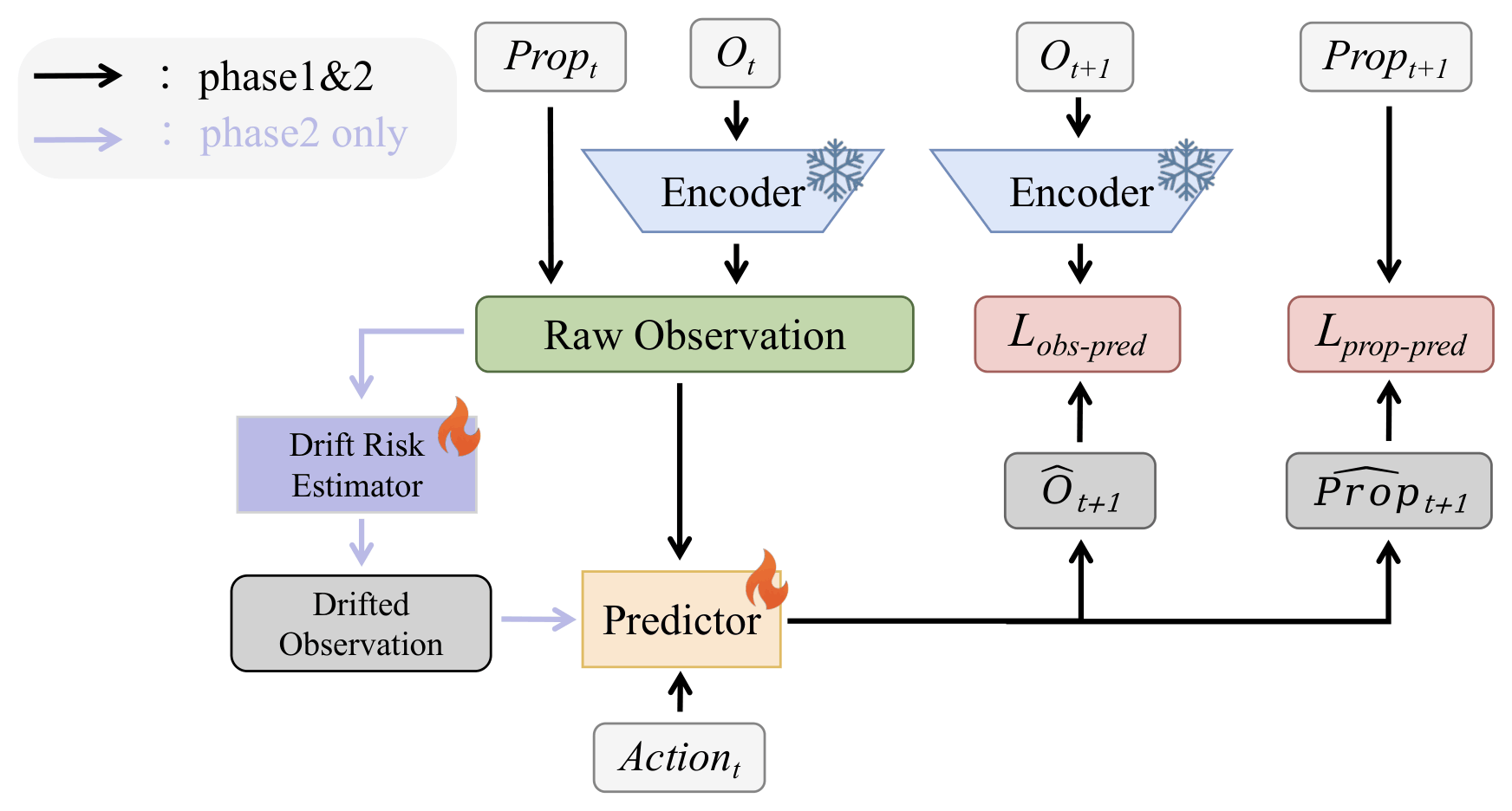}
\caption{Overview of \method{}. In both training phases (black
arrows), the frozen encoder maps observations to latent representations and the
action-conditioned predictor forecasts the next observation and proprioceptive
state. During drift-aware post-training (light-purple arrows), the drift-risk
estimator identifies vulnerable regions, guides drift corruption, and
trains the predictor to recover clean future targets. Flame and snowflake symbols
denote trainable and frozen modules, respectively.}
\label{fig:architecture_overview}
\end{figure*}

\yin{To address compounding errors in autoregressive latent rollouts, we present
\method{}, a drift-aware latent world model for robust long-horizon prediction.
Starting from a trained predictor, we measure the positive
excess of autoregressive over teacher-forced error at multiple long horizons
and store the resulting token-level risk maps and signed drift vectors in a
drift experience pool. A compact drift risk estimator conditioned on rollout
tokens, actions, and context then selects the most vulnerable tokens for
structured corruption, and the shared predictor is trained to recover the next
clean latent state (Figure~\ref{fig:architecture_overview}). Every added
component is discarded at inference.}

\yin{Across six goal-conditioned navigation and manipulation tasks, \method{}
consistently and substantially improves planning success over the strongest
latent world-model baseline. These gains span both navigation and manipulation
settings while retaining the same CEM planner and adding no inference-time
recovery module.}

Our contributions are \yin{threefold:}
\begin{itemize}
    \item \yin{We introduce a drift experience pool that isolates long-horizon
    drift as the positive excess of autoregressive over teacher-forced error. It
    is constructed from no-gradient rollouts at three long horizons and stores
    horizon-specific risk maps, signed drift vectors, and context/action
    descriptors for similarity-based retrieval.}
    \item \yin{We introduce a training-time drift risk estimator that predicts
    per-token risk at each horizon from rollout tokens, actions, and context,
    and selects a fixed fraction of tokens. Pool-derived supervision aligns its
    predictions with empirical excess drift, while a gradient-reversed recovery
    signal encourages challenging selections.}
    \item \yin{We evaluate Drift-JEPA across diverse simulated scenarios in
    Metaworld, Push-T, and Wall. The results demonstrate
    that Drift-JEPA produces more accurate future-state predictions and enables
    better action execution across these settings.}
\end{itemize}

\section{Related Work}
\label{sec:related_work}

\paragraph{Latent world models.}
Latent world models (LWMs) model dynamics in compact representations, avoiding
pixel-reconstruction cost and irrelevant detail. Early recurrent latent
dynamics support planning and policy learning
\citep{hafner2019planet,hafner2019dream,hafner2023dreamerv3}. DINO-WM predicts
frozen DINOv2 features, whereas PLDM learns a plannable space from reward-free
data \citep{zhou2024dino,sobal2025pldm}. V-JEPA~2 couples a video encoder with
an action-conditioned predictor \citep{assran2025vjepa2}, and JEPA-WM identifies
effective AdaLN and RoPE conditioning \citep{terver2026drives}. These models
pass predicted latent states to a separate planner or policy.

Recent work extends LWMs toward latent world-action models (LWAMs), coupling
predictive representations to action generation. LAPA learns VQ-VAE latent
actions from unlabeled frame transitions, predicts them from observations and
language, and then grounds the codes with limited robot labels
\citep{ye2025lapa}. UniVLA autoregressively models unified vision, language, and
action tokens and transfers video dynamics through world-model post-training
\citep{wang2025univla}.

\paragraph{Joint-embedding predictive architectures.}
JEPA models predict future representations rather than reconstructing pixels.
I-JEPA establishes this objective for images \citep{assran2023ijepa}, and
V-JEPA extends feature prediction to spatiotemporal video representations
\citep{bardes2024vjepa}. Subsequent JEPA-based world models explore how to
learn a non-collapsed representation for planning. LeWorldModel uses
end-to-end latent prediction with SigReg-style Gaussian regularization
\citep{maes2026leworldmodel}, while PLDM combines predictive learning with
VICReg-style regularization and inverse dynamics
\citep{bardes2022vicreg,sobal2025pldm}.
DINO-WM instead stabilizes latent dynamics with frozen DINOv2 features
\citep{zhou2024dino}. Drift-JEPA follows the reconstruction-free latent-prediction
paradigm, but its contribution is drift-aware post-training for the
off-manifold states generated by long autoregressive rollouts.

\paragraph{Autoregressive distribution shift.}
Feeding predictions back as inputs creates compounding distribution shift in
sequential prediction \citep{ross2011dagger,venkatraman2015multistep}.
\yin{Scheduled sampling exposes models to mixed observed and generated inputs}
\citep{bengio2015scheduled}. \yin{Latent overshooting trains models across
imagined transitions} \citep{hafner2019dream,terver2026drives}.
\yin{Hallucinated Replay trains models to recover from their own errors}
\citep{talvitie2017selfcorrecting}. \yin{Recent latent models use partially
denoised rollouts or perturb visual states and actions to narrow the planning
train--test gap} \citep{sun2026vggtworld,parthasarathy2025closing}.
\yin{Unlike these methods, \method{} addresses long-horizon autoregressive
drift by measuring its token-level structure under the current context and
actions, then using it to guide targeted recovery.}

\section{Method}
\label{sec:method}

\subsection{Problem Formulation}
\label{sec:problem}

We consider reward-free offline trajectories
\begin{equation}
 \mathcal{D}=\{(o_0,a_0,o_1,a_1,\ldots,o_T)\},
 \label{eq:dataset}
\end{equation}
where $o_t$ is an image observation and $a_t$ is a continuous action. A frozen
encoder $E$ maps each observation to a patch-token state
$z_t=E(o_t)\in\mathbb{R}^{N\times D}$. An action-conditioned predictor
$F_\theta$ is first trained to predict the next encoded state from clean
encoder features. We write $F_\theta$ as a one-step map for clarity and
suppress its context window and proprioceptive inputs.

At inference, a planner encodes the current observation and a visual goal,
samples candidate action sequences, and evaluates each candidate by rolling the
predictor forward autoregressively as follows.
\begin{align}
 \hat z^{\mathrm{AR}}_{t+1}
 &=F_\theta(z_t,a_t),\nonumber\\
 \hat z^{\mathrm{AR}}_{t+h}
 &=F_\theta(\hat z^{\mathrm{AR}}_{t+h-1},a_{t+h-1}),\quad h>1.
 \label{eq:ar_rollout}
\end{align}
The planner ranks candidates by the distance between their imagined terminal
states and the encoded goal, executes the first selected action, and replans
from the next observation. This pipeline exposes a train--inference mismatch.
Training conditions $F_\theta$ on clean states $z_t$, whereas inference
conditions it on its own predictions after the initial state. Consequently, an
early residual changes the input to the next prediction and can compound over
the rollout. We refer to this self-conditioning displacement from the clean
encoder trajectory as \emph{autoregressive drift}. It can distort candidate
ranking even when clean-input prediction is accurate.

The goal of \method{} is to reduce this inference-time drift while preserving
the same encoder, autoregressive predictor, and planning pipeline. Rather than
adding an online correction module, it post-trains $F_\theta$ to recover from
the structured off-manifold states produced by its own rollouts. The deployed
predictor therefore reduces long-horizon deviation without changing the
planner's inference interface.

\subsection{Overview of \method{}}
\label{sec:method_overview}

\method{} is organized around three components that together support
drift-aware post-training. The \emph{drift experience pool} compares
autoregressive and teacher-forced rollouts under the
same recorded context and actions. Their contrast isolates the additional
error caused by self-conditioning and stores both where this excess error
occurs and the signed feature displacement. The \emph{Drift Risk
Estimator} retrieves pool experiences matched to a current rollout and learns
to predict their horizon-dependent token risk from the rollout state, context,
and actions. Finally, \emph{drift-aware predictor training} uses the estimator to
select vulnerable tokens, applies pool-derived or complementary corruptions,
and trains the shared predictor to recover the clean future state. The pool,
estimator, and corruption path are used only during post-training. Inference
uses the post-trained predictor and the original planner unchanged.

\subsection{Drift experience pool}
\label{sec:drift_pool}

\paragraph{From autoregressive error to drift.}
The autoregressive residual is recursive rather than an independent error at
each step. Let
$\delta_h=\hat z^{\mathrm{AR}}_{t+h}-z_{t+h}$ denote the accumulated residual
and let
$\eta_{h+1}=F_\theta(z_{t+h},a_{t+h})-z_{t+h+1}$ denote the prediction error
when the input remains clean. Then
\begin{align}
 \delta_{h+1}&=\xi_{h+1}+\eta_{h+1},\nonumber\\
 \xi_{h+1}
 &=F_\theta(z_{t+h}+\delta_h,a_{t+h})
 -F_\theta(z_{t+h},a_{t+h}),
 \label{eq:drift_propagation}
\end{align}
where $\xi_{h+1}$ is the additional change induced by feeding the previous
residual back into the predictor. Repeated feedback can move the rollout away
from the encoder manifold, with a pattern that depends on horizon, spatial
content, and actions.

\begin{figure}[t]
\centering
\includegraphics[width=0.98\columnwidth]{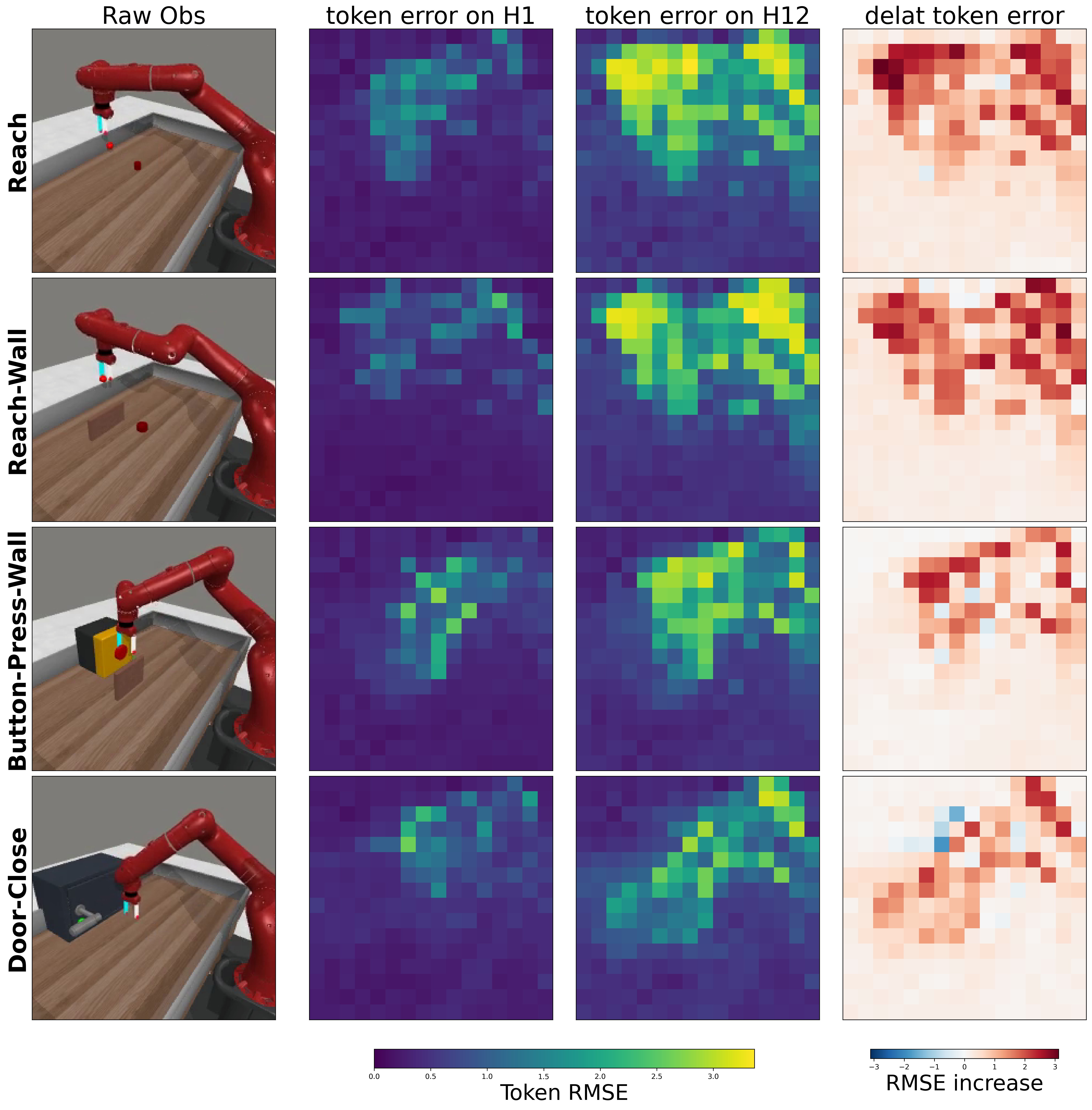}
\caption{Long-horizon error accumulation on held-out Metaworld tasks. Each row
shows the target observation, the AR token-RMSE maps at an early and a late
rollout horizon, and their difference. Each trajectory-disjoint example is the
one nearest its task's median error accumulation.}
\label{fig:token_error_map}
\end{figure}

Figure~\ref{fig:token_error_map} illustrates this recursive shift. Errors grow
with rollout horizon and concentrate around task-relevant regions rather than
increasing uniformly over the image. This motivates representing drift at the
token level and across multiple horizons.

\paragraph{Counterfactual drift extraction.}
Raw autoregressive error is not a specific drift measure because it also
contains ordinary clean-input prediction error, observation ambiguity, and difficult
feature components. To remove these factors, we pair every autoregressive
rollout with a teacher-forced counterfactual under the same initial context and
recorded actions.
\begin{equation}
 \hat z^{\mathrm{TF}}_{t+h}
 =F_\theta(z_{t+h-1},a_{t+h-1}).
 \label{eq:tf_rollout}
\end{equation}
For token $i$ and horizon $h$, we compute
\begin{align}
 e^{\mathrm{TF}}_{h,i}
 &=\operatorname{RMS}(\hat z^{\mathrm{TF}}_{t+h,i}-z_{t+h,i}),\nonumber\\
 e^{\mathrm{AR}}_{h,i}
 &=\operatorname{RMS}(\hat z^{\mathrm{AR}}_{t+h,i}-z_{t+h,i}),\nonumber\\
 d_{h,i}&=[e^{\mathrm{AR}}_{h,i}-e^{\mathrm{TF}}_{h,i}]_+ .
 \label{eq:excess_drift}
\end{align}
The positive excess $d_{h,i}$ retains error attributable to self-conditioning
while excluding error already present in the teacher-forced prediction. The
signed residual
$\Delta z_{h,i}=\hat z^{\mathrm{AR}}_{t+h,i}-z_{t+h,i}$ preserves the
feature-space direction needed to replay how the rollout departed from the
clean trajectory.

\paragraph{Pool construction.}
Using the stage-one predictor, we collect paired rollouts at a set of horizons
$\mathcal H$ without gradients. For each stored experience $b$, the excess
drift is rank-normalized across spatial tokens to form a horizon-specific
relative-risk target
$q_{b,i,h}=\operatorname{ranknorm}(d_{b,h,i})$. An aggregate map summarizes
risk across horizons,
\begin{equation}
 G_{b,i}=\sum_{h\in\mathcal{H}}\rho_h q_{b,i,h}.
 \label{eq:drift_bank}
\end{equation}
Here, $\rho_h$ weights the rollout horizons. Each experience stores the
horizon-specific risk maps, aggregate map, signed drift vectors, a pooled
context descriptor $c_b$, and an action-sequence descriptor $a_b$. The
resulting pool is fixed during post-training. It is an empirical collection of
model-specific drift, rather than an online replay buffer or a learned memory.
Implementation choices for pool size, horizons, and tensorization are reported
in the supplementary material.

\subsection{Drift risk estimator}
\label{sec:risk_estimator}

The pool records empirical drift but does not directly determine which stored
experience is relevant to a new rollout. We therefore train a conditional
estimator $f_\phi$ that converts pool information into token-level risk for the
current state. Given a short self-rollout $\hat z_r$, its clean-prefix context
$c$, and the aligned action $a_r$, the estimator predicts one risk logit per
token and pool horizon.
\begin{align}
 u_{r,i} &= W_z\operatorname{LN}(\hat z_{r,i})+W_c c+W_a a_r,\\
 R_{r,i,:} &= f_\phi(u_{r,i})\in\mathbb{R}^{|\mathcal{H}|},
 \label{eq:risk_head}
\end{align}
where $c$ is obtained from the final clean prefix state and the learned
projections place token, context, and action information in a shared space.
These inputs are detached from the world-model rollout for direct risk
supervision.

To obtain a supervision target, we retrieve the experience whose context and
action descriptors are most similar to those of the current rollout.
\begin{equation}
 b^*=\arg\max_b\left[
 \lambda_c\cos(c,c_b)+\lambda_a\cos(\bar a,a_b)\right],
 \label{eq:bank_retrieval}
\end{equation}
where $\bar a$ summarizes the current action sequence and
$\lambda_c,\lambda_a$ control descriptor similarity. The retrieved
horizon-specific maps directly supervise the estimator.
\begin{equation}
 \mathcal{L}_{\mathrm{risk}}=
 \operatorname{SmoothL1}\!\left(\sigma(R_{r,i,h}),q_{b^*,i,h}\right).
 \label{eq:risk_supervision}
\end{equation}
The loss is evaluated across rollout steps, spatial tokens, and horizons.
Thus, the estimator learns relative excess-drift risk from the pool, rather
than task-failure probability or reward.

\begin{figure}[t]
\centering
\includegraphics[width=0.98\columnwidth]{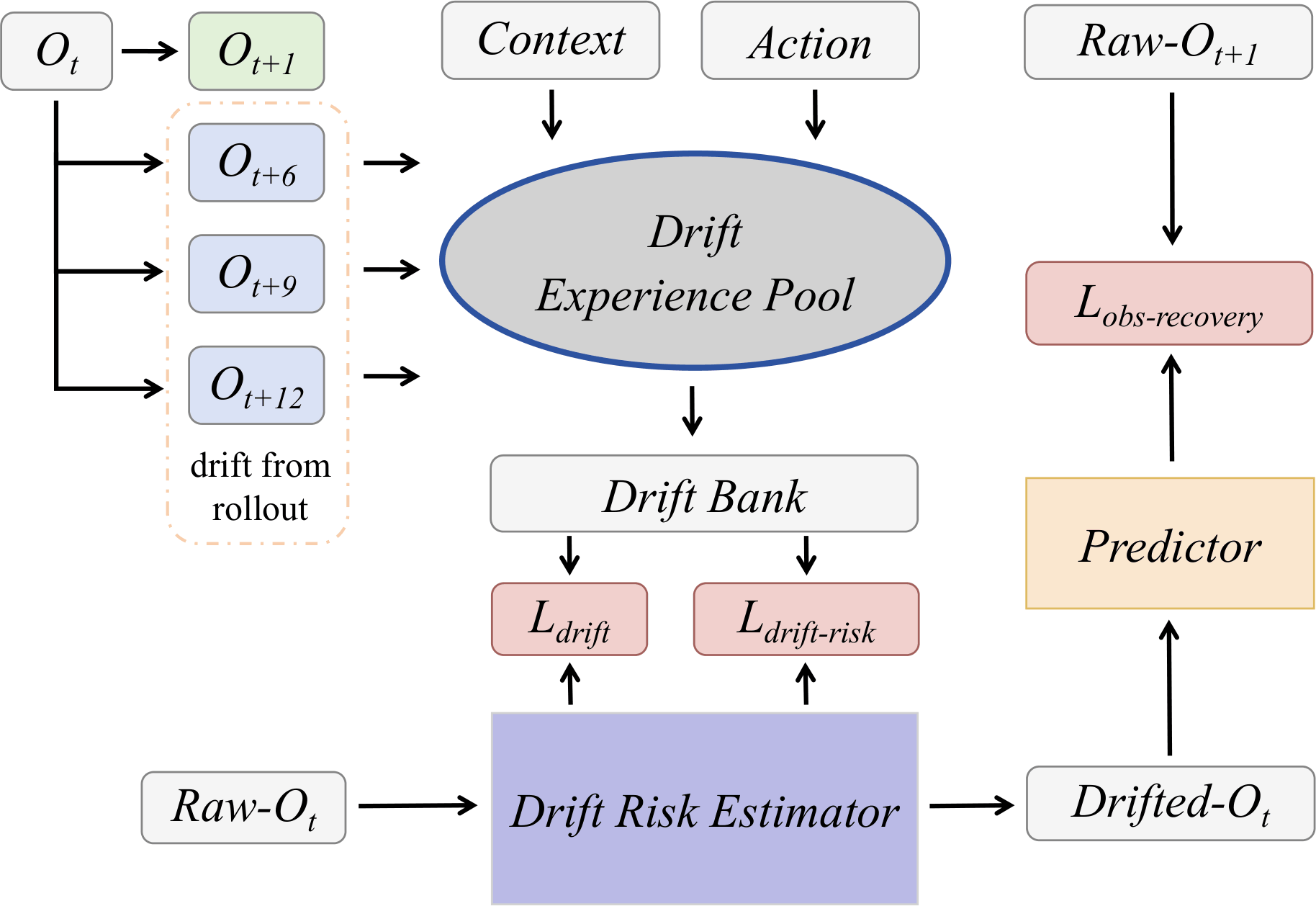}
\caption{Training workflow of the drift risk estimator. No-gradient rollouts at
multiple horizons populate a fixed drift experience pool. During post-training,
the estimator selects a hard token mask for structured corruption, and the
shared predictor recovers the next clean latent state.}
\label{fig:drift_mask}
\end{figure}

Learnable horizon weights aggregate the predicted logits into
$S_{r,i}=\sum_{h\in\mathcal H}\alpha_hR_{r,i,h}$. A straight-through Gumbel
top-$k$ operator \citep{xie2019subset} converts these scores into a hard token
mask while retaining a surrogate gradient for training. This mask is the
interface through which the estimator guides predictor post-training
(Figure~\ref{fig:drift_mask}).

\subsection{Drift-Aware Predictor Training}
\label{sec:predictor_training}

The risk mask focuses training on tokens that are likely to drift under the
current context and actions. For every selected token, we sample a structured
corruption from replayed drift, Gaussian perturbation, token dropout, or a
learned mask token. Replayed drift adds the retrieved signed residual
$\Delta z_{b^*,h,i}$, preserving the empirical direction of self-conditioning
error. The other corruptions broaden local coverage around these vulnerable
regions. Writing $m_{r,i}$ for the estimator's hard selection and
$\mathcal C(\hat z_{r,i};b^*)$ for the sampled corruption, the predictor input
is
\begin{equation}
 \tilde z_{r,i}=(1-m_{r,i})\hat z_{r,i}
 +m_{r,i}\mathcal C(\hat z_{r,i};b^*).
 \label{eq:structured_corruption}
\end{equation}
The corrupted rollout is combined with the clean prefix and passed through the
same predictor $F_\theta$, which is trained to recover the next clean encoded
state. No separate recovery network is introduced.

The recovery objective combines selected-token reconstruction, consistency on
unselected context tokens, and proprioceptive prediction.
\begin{equation}
 \mathcal{L}_{\mathrm{rec}}=
 \lambda_{\mathrm{mask}}\mathcal{L}_{\mathrm{mask}}
 +\lambda_{\mathrm{ctx}}\mathcal{L}_{\mathrm{ctx}}
 +\lambda_p\mathcal{L}_p.
 \label{eq:recovery}
\end{equation}
It is optimized together with clean-input prediction, short sequential rollout
training, and the estimator's pool supervision.
\begin{equation}
 \mathcal{L}_{\mathrm{total}}=
 \mathcal{L}_{\mathrm{clean}}+
 \lambda_{\mathrm{roll}}\mathcal{L}_{\mathrm{roll}}+
 \lambda_{\mathrm{rec}}\mathcal{L}_{\mathrm{rec}}+
 \lambda_{\mathrm{risk}}\mathcal{L}_{\mathrm{risk}}.
 \label{eq:total_loss}
\end{equation}
Self-rollout construction uses stop-gradient, while recovery gradients update
the predictor and pass through the straight-through mask. A gradient-reversal
path \citep{ganin2016domain} encourages the estimator to expose
difficult-to-recover regions, while its direct pool-supervision gradient remains
unreversed. Exact rollout lengths, corruption distributions, loss weights, and
optimization settings are deferred to the supplementary material. After
post-training, all drift-specific training components are discarded and CEM
uses $F_\theta$ exactly as in Equation~\eqref{eq:ar_rollout}.

\section{Experiments}
\label{sec:experiments}

\begin{table*}[!t]
\centering
\setlength{\tabcolsep}{5.5pt}
\begin{tabular}{lrrrrrr}
\toprule
Method & Reach & Reach-Wall & Button-Press-Wall & Door-Close & Push-T & Wall \\
\midrule
DINO-WM & $\meanstd{44.8}{8.9}$ & $\meanstd{35.1}{9.4}$
& $\meanstd{30.2}{4.9}$ & $\meanstd{4.3}{2.2}$
& $\meanstd{66.0}{4.7}$ & $\meanstd{64.1}{4.6}$ \\
\jepawm{} & $\meanstd{58.2}{9.3}$ & $\meanstd{41.6}{10.0}$
& $\meanstd{23.5}{6.7}$ & $\meanstd{14.3}{4.7}$
& $\meanstd{70.1}{2.8}$ & $\meanstd{78.8}{3.9}$ \\
\method{} & $\bestmeanstd{90.7}{0.9}$ & $\bestmeanstd{69.7}{1.2}$
& $\bestmeanstd{44.7}{1.7}$ & $\bestmeanstd{55.7}{4.2}$
& $\bestmeanstd{73.7}{2.9}$ & $\bestmeanstd{85.0}{2.2}$ \\
\bottomrule
\end{tabular}
\caption{Mean planning success rates over three evaluation seeds (\%, higher is
better) on six tasks across Metaworld, Push-T, and Wall. Values are reported as
the mean $\pm$ standard deviation across the three seed-level success rates.
Bold numbers indicate the best mean result in each task.}
\label{tab:planning_results}
\end{table*}

\begin{figure}[!t]
\centering
\includegraphics[width=0.98\columnwidth]{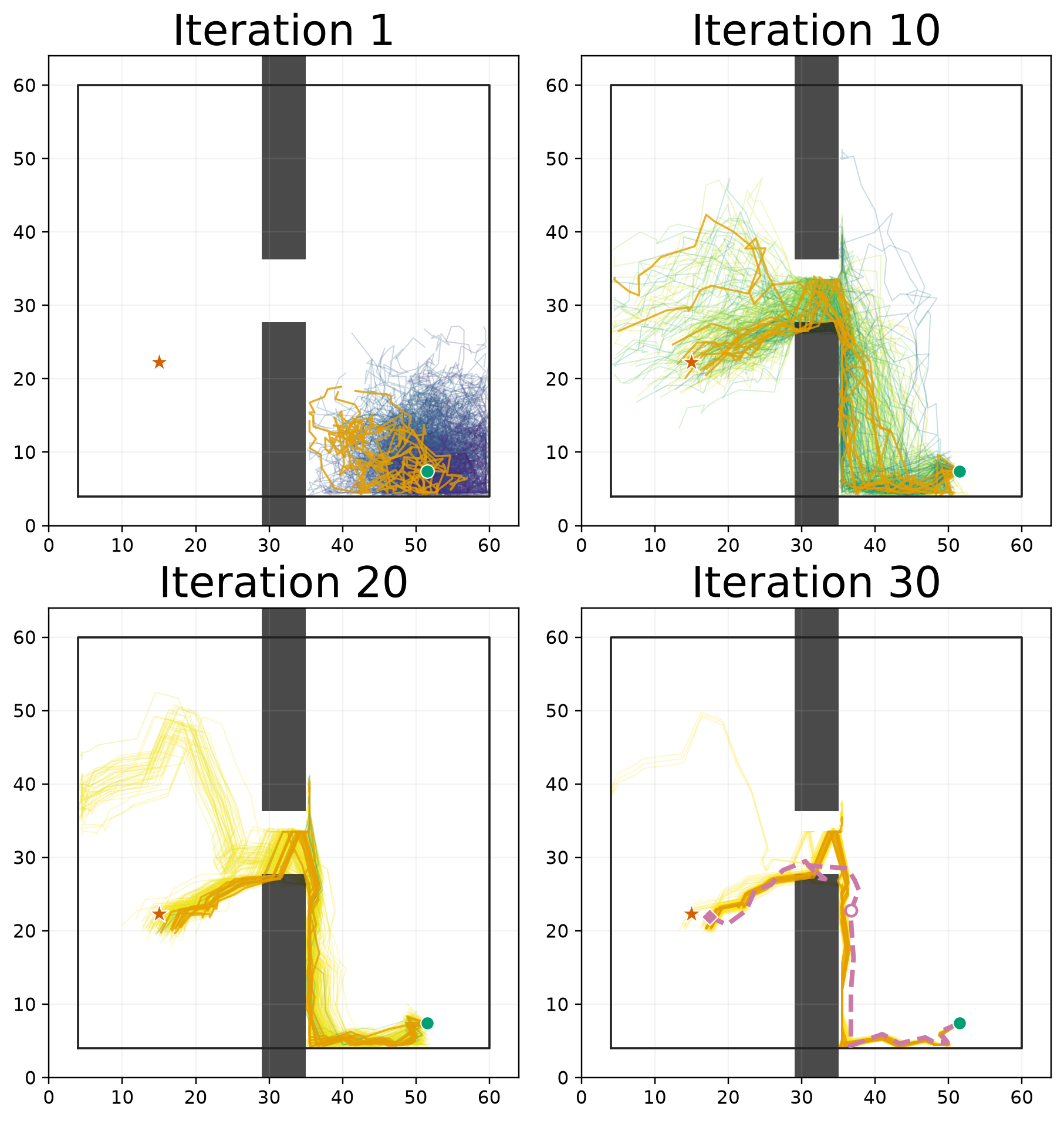}
\caption{\yin{CEM optimization for a representative successful Wall episode
with \method{} at iterations 1, 10, 20, and 30 of the initial planning step.
Thin curves show candidate rollouts colored by predicted terminal cost (yellow
is lower), with elites in orange. Dark regions mark the wall, while the green
circle and orange star mark the start and goal.}}
\label{fig:wall_cem_paths}
\end{figure}

\subsection{Experimental Setup}

\paragraph{Environments.}
We evaluate six tasks across three environments.
\begin{itemize}
\item \textbf{Metaworld}~\citep{yu2020metaworld} is a benchmark suite of 50
simulated robotic manipulation tasks with a Sawyer arm, each defined by an
object interaction and a goal. We evaluate four tasks, namely Reach, Reach-Wall,
Button-Press-Wall, and Door-Close.
\item \textbf{Push-T}~\citep{chi2024diffusion} is a 2D non-prehensile manipulation task
in which the agent pushes a T-shaped object to a target pose through physical
contact.
\item \textbf{Wall}~\citep{zhou2024dino} is a 2D continuous-navigation task in
which the agent navigates through a two-room maze to a designated target point.
\end{itemize}

\paragraph{Baselines.}
We evaluate two representative latent world models.
\begin{itemize}
\item \textbf{JEPA-WM}~\citep{terver2026drives} is a joint-embedding predictive
world model that combines a frozen visual encoder with an action-conditioned
predictor using Adaptive Layer Normalization and rotary position embeddings for
goal-conditioned planning with CEM.
\item \textbf{DINO-WM}~\citep{zhou2024dino} is a reconstruction-free world model
that learns latent dynamics on top of frozen, pre-trained DINOv2 visual features
and performs zero-shot goal-conditioned planning directly in the resulting
representation space.
\end{itemize}

\paragraph{Implementation Details.}
For a fair and controlled comparison, all three methods use the same frozen
DINOv2 ViT-S/14 visual encoder~\citep{oquab2024dinov2}. They also use the same CEM
parameters and rank candidate action sequences by the L2 distance between
their predicted terminal latents and the encoded visual goal. The planner
executes the first action of the selected sequence and replans from the next
observation. On each task, every model is evaluated using three independent
random seeds. We report the mean and standard deviation of the seed-level
success rates. Both Phase 1 and Phase 2 training of \method{} are conducted on
a single NVIDIA A100-SXM4-80GB GPU. The planning evaluations are also
conducted on a single NVIDIA A100 GPU.

\subsection{Planning Results}

\yin{We evaluate whether drift-aware post-training improves goal-conditioned
planning across manipulation, object pushing, and navigation. Task-level success,
training and inference efficiency, and qualitative CEM behavior together show
more reliable planning under matched encoders and planning budgets.}

\textbf{Drift-aware post-training delivers consistent planning gains across
manipulation and navigation tasks.} Table~\ref{tab:planning_results} shows that
\method{} achieves the highest success rate on all six tasks. Averaged across
the six settings, it reaches $69.9\%$, outperforming \jepawm{} and DINO-WM by
$22.2$ and $29.2$ percentage points, respectively. The advantage is most
pronounced on the four Metaworld manipulation tasks, where \method{} attains a
$65.2\%$ average success rate, compared with $34.4\%$ for \jepawm{} and
$28.6\%$ for DINO-WM. Its gains on Push-T and Wall further show that the
improvement extends beyond robotic manipulation to contact-rich object pushing
and obstacle-constrained navigation.

\begin{figure}[!b]
\centering
\includegraphics[width=\columnwidth]{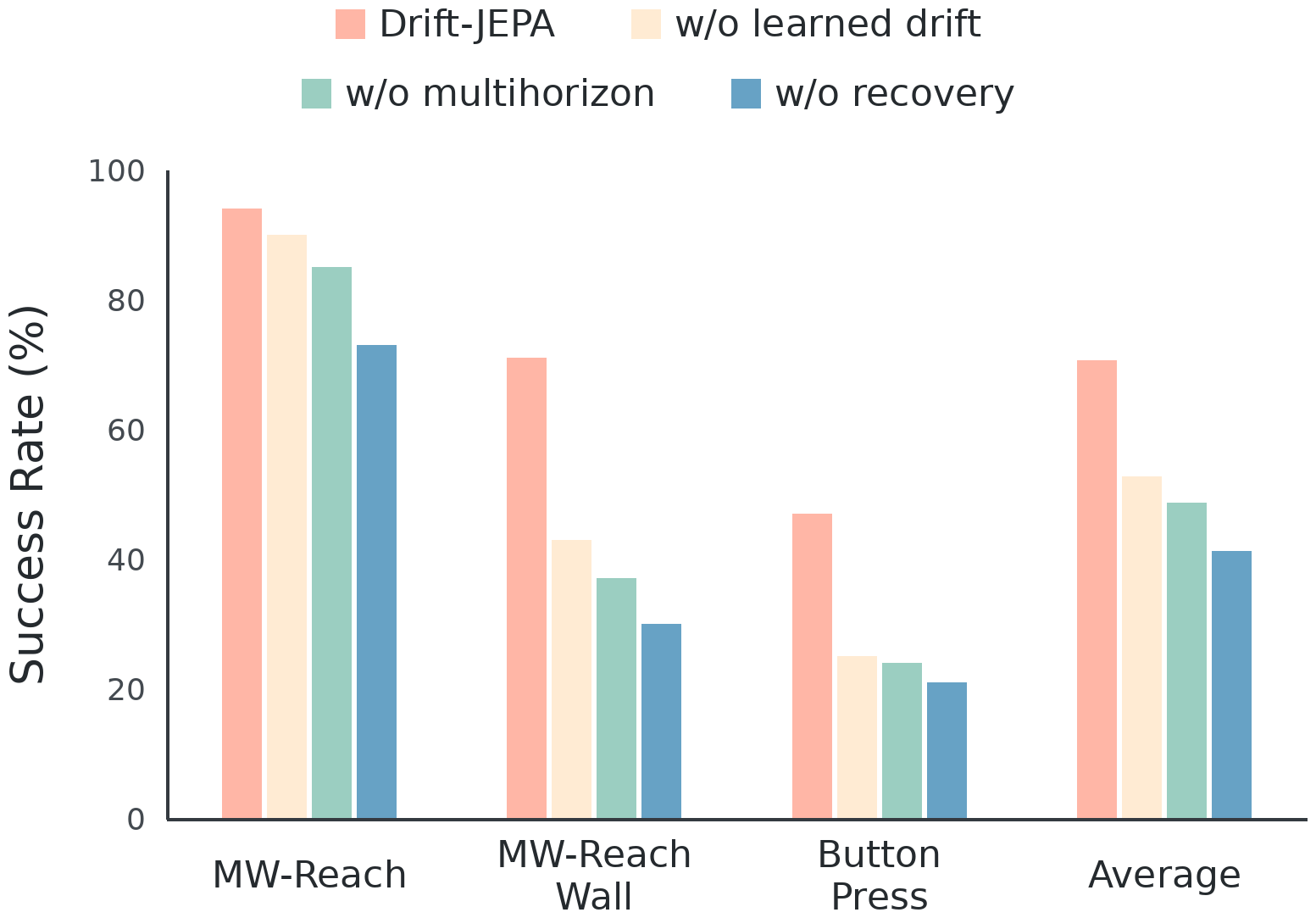}
\caption{Ablation study on three Metaworld tasks. Bars report planning
success rates (\%, higher is better) for full \method{} and variants without
learned drift modeling, multi-horizon training, or recovery. Average denotes the
mean success rate across the three tasks.}
\label{fig:component_ablation}
\end{figure}

\textbf{Drift-JEPA requires less training and adds no inference-time model or
search overhead.} On Meta-World, Phase 1 and
Phase 2 of \method{} require only two epochs in total, whereas both \jepawm{}
and DINO-WM are trained for 50 epochs. Thus, \method{} uses only $4\%$ as many
training epochs as the baselines. All methods use the same encoder, predictor
backbone, planning cost, and CEM parameters, while the drift risk estimator is
discarded after post-training. Under these matched inference conditions, the
consistent improvements indicate that drift-aware post-training makes imagined
latent trajectories more robust, rather than benefiting from a larger deployed
model or a more expensive planner. The following analyses isolate how
conditional drift selection and recovery contribute to this improvement.

\textbf{CEM progressively concentrates candidates along a feasible route.}
Figure~\ref{fig:wall_cem_paths} illustrates how the latent planning objective
shapes candidate trajectories in the obstacle-constrained Wall environment.
The initial population is diffuse and largely remains on the start side of the
wall. By iterations 10 and 20, low-cost candidates increasingly pass through
the opening, and the final elites form a concentrated route from the start to
the goal side. The recorded closed-loop trajectory follows the same passage
while replanning and reaches the goal. This single-episode visualization is
qualitative, but it complements the aggregate success rates by showing that the
predicted latent costs support coherent, collision-aware CEM refinement rather
than only improving the final success metric.

\subsection{Ablation Study}

\yin{We construct component-wise ablations on three Meta-World tasks to
investigate how learned conditional drift modeling, multi-horizon supervision,
and clean-future recovery affect goal-conditioned planning success. Each
variant removes or simplifies one component while retaining the rest of the
framework, allowing us to isolate its contribution to robust long-horizon
prediction and planning. Figure~\ref{fig:component_ablation} presents the
corresponding results.}

\yin{\textbf{Learned conditional drift modeling improves planning success.}
By conditioning risk estimation on the current context and actions, the learned
estimator localizes rollout-specific vulnerable tokens. This conditional
localization improves average planning success by $18.0$ percentage points.
Replacing the learned estimator with fixed corruption locations lowers the
average success rate from $70.7\%$ to $52.7\%$, despite retaining drift injection
and recovery. The reduction is $4$ points on Reach, but increases to $28$ points
on Reach-Wall and $22$ points on Button-Press-Wall, indicating that
context-dependent localization is particularly important when predictions must
preserve obstacle geometry and sustained object interactions.}

\yin{\textbf{Multi-horizon supervision improves planning success.}
By modeling how token-level drift risk changes across rollout horizons, joint
supervision at $H=\{6,9,12\}$ improves average planning success by $22.0$
percentage points. Modeling drift at only a single horizon reduces the average
success rate from $70.7\%$ to $48.7\%$, with drops of $9$, $34$, and $23$ points
on Reach, Reach-Wall, and Button-Press-Wall, respectively. The much larger
degradation on the latter two tasks shows that drift patterns change as errors
accumulate and that single-horizon supervision provides insufficient temporal
coverage for long-horizon interaction.}

\yin{\textbf{Clean-future recovery provides the largest improvement in planning
success.} By teaching the predictor to map corrupted rollout states back toward
clean future latents, this correction mechanism improves average planning
success by $29.4$ percentage points. Removing recovery causes the largest
average decrease, from $70.7\%$ to $41.3\%$, and lowers success by $21$, $41$,
and $26$ points on Reach, Reach-Wall, and Button-Press-Wall, respectively. This
consistent decline shows that identifying vulnerable tokens and replaying
likely drift are not sufficient on their own. The predictor must explicitly
learn to correct these off-manifold states before their errors compound over
long rollouts.}

\subsection{Long-Horizon Rollout Analysis}

\begin{figure}[t]
\centering
\includegraphics[width=0.98\columnwidth]{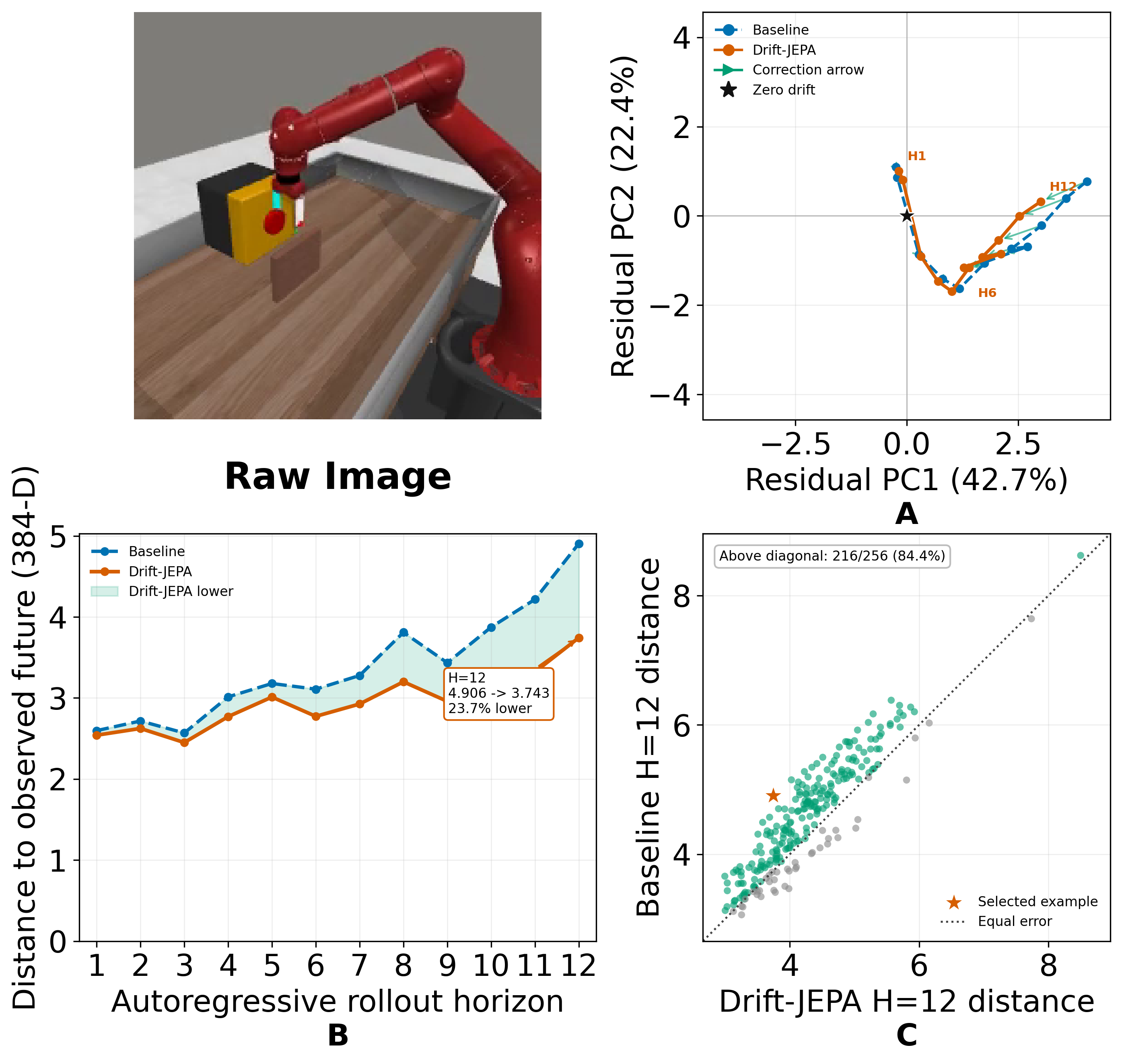}
\caption{Held-out comparison of \method{} and the phase-1 baseline on
Button-Press-Wall. Panel (A) shows latent residual trajectories, and panel (B)
reports Euclidean prediction errors across rollout horizons. Panel (C) compares
paired endpoint errors at $H=12$ across held-out trajectories.}
\label{fig:button_press_wall_rollout}
\end{figure}

We directly test whether drift-aware post-training keeps long-horizon latent
rollouts closer to the observed trajectory as self-conditioning errors
accumulate. Holding the initial clean context and logged actions fixed isolates
the change in rollout dynamics between the phase-1 baseline and \method{}
(Figure~\ref{fig:button_press_wall_rollout}).

\textbf{Drift-aware post-training recovers autoregressive rollout states toward
the observed future.} Panel A visualizes this recovery on one held-out window by
projecting both models' residual trajectories onto a shared PCA basis. Each
residual is the difference between a predicted and observed future latent.
Because both rollouts use the same clean context and logged actions, the arrows
from the baseline residuals to their \method{} counterparts isolate how
post-training redirects error propagation. These corrections produce a
trajectory whose $H=12$ endpoint is closer to the zero-drift reference. This is
a qualitative view of recovery. PCA is used only for visualization, while the
quantitative comparisons use the original latent space.

\textbf{The recovered rollouts predict future states more accurately across
both rollout horizons and held-out trajectories.} Panel B shows that, on the
selected window, \method{} remains closer to the observed future at every
horizon, with the gap widening late in the rollout as self-conditioning errors
accumulate. At $H=12$, the distance decreases from $4.906$ to $3.743$, a
$23.7\%$ reduction. Panel C pairs the two models' $H=12$ distances across all
256 held-out windows. With baseline error on the vertical axis, 216 points
($84.4\%$) lie above the equal-error diagonal and favor \method{}. The mean
paired reduction is $0.320$, with a 95\% bootstrap interval of $[0.277, 0.362]$.
Although the orange-star window is selected for its maximum $H=12$ reduction
and is illustrative, the paired analysis shows that closer future predictions
are a consistent held-out effect, distinct from the planning success rates in
Table~\ref{tab:planning_results}.

An additional controlled matched-drift recovery diagnostic in the supplementary
material injects the same retrieved signed drift into both predictors, isolating
robustness to off-manifold perturbations from ordinary clean-rollout accuracy.

\section{Limitations}

Although all drift-specific components are removed after post-training, the
additional learnable drift risk estimator increases GPU-memory demand during
training. This overhead becomes more pronounced with large batch sizes and may
require partitioning each batch across devices together with auxiliary
multi-GPU training strategies, complicating training under limited memory
budgets. This limitation motivates more memory-efficient estimator designs and
distributed training implementations.

\section{Conclusion}

To address compounding errors in autoregressive latent rollouts, we present
Drift-JEPA, a drift-aware latent world model for robust long-horizon prediction.
It stores empirical multi-horizon self-conditioning drift in a drift experience
pool and uses a context- and action-conditioned drift risk estimator to target
vulnerable tokens for structured corruption and recovery. Across six
manipulation and navigation tasks in Metaworld, Push-T, and Wall, Drift-JEPA
consistently improves latent rollout quality and goal-conditioned planning
success. All drift-specific components are removed after post-training,
leaving the inference-time model and planner unchanged. These results
demonstrate that training on structured, model-specific drift is an effective
way to improve the reliability of reconstruction-free world models for
long-horizon visual planning.

\bibliography{references}

@article{ha2018worldmodels,
  title   = {World Models},
  author  = {Ha, David and Schmidhuber, J{\"u}rgen},
  journal = {arXiv preprint arXiv:1803.10122},
  year    = {2018}
}

@inproceedings{hafner2019planet,
  title     = {Learning Latent Dynamics for Planning from Pixels},
  author    = {Hafner, Danijar and Lillicrap, Timothy and Fischer, Ian and
               Villegas, Ruben and Ha, David and Lee, Honglak and
               Davidson, James},
  booktitle = {International Conference on Machine Learning},
  pages     = {2555--2565},
  year      = {2019}
}

@inproceedings{chua2018pets,
  title     = {Deep Reinforcement Learning in a Handful of Trials Using
               Probabilistic Dynamics Models},
  author    = {Chua, Kurtland and Calandra, Roberto and McAllister, Rowan and
               Levine, Sergey},
  booktitle = {Advances in Neural Information Processing Systems},
  volume    = {31},
  year      = {2018}
}

@inproceedings{ross2011dagger,
  title     = {A Reduction of Imitation Learning and Structured Prediction to
               No-Regret Online Learning},
  author    = {Ross, St{\'e}phane and Gordon, Geoffrey and Bagnell, Drew},
  booktitle = {Proceedings of the Fourteenth International Conference on
               Artificial Intelligence and Statistics},
  pages     = {627--635},
  year      = {2011}
}

@inproceedings{venkatraman2015multistep,
  title     = {Improving Multi-Step Prediction of Learned Time Series Models},
  author    = {Venkatraman, Arun and Hebert, Martial and Bagnell, J. Andrew},
  booktitle = {Proceedings of the Twenty-Ninth AAAI Conference on Artificial
               Intelligence},
  pages     = {3024--3030},
  year      = {2015}
}

@inproceedings{bardes2022vicreg,
  title     = {{VICReg}: Variance-Invariance-Covariance Regularization for
               Self-Supervised Learning},
  author    = {Bardes, Adrien and Ponce, Jean and LeCun, Yann},
  booktitle = {International Conference on Learning Representations},
  year      = {2022}
}

@inproceedings{xie2019subset,
  title     = {Reparameterizable Subset Sampling via Continuous Relaxations},
  author    = {Xie, Sang Michael and Ermon, Stefano},
  booktitle = {Proceedings of the Twenty-Eighth International Joint Conference
               on Artificial Intelligence},
  pages     = {3919--3925},
  year      = {2019}
}

@article{ganin2016domain,
  title   = {Domain-Adversarial Training of Neural Networks},
  author  = {Ganin, Yaroslav and Ustinova, Evgeniya and Ajakan, Hana and
             Germain, Pascal and Larochelle, Hugo and Laviolette, Fran{\c{c}}ois
             and Marchand, Mario and Lempitsky, Victor},
  journal = {Journal of Machine Learning Research},
  volume  = {17},
  number  = {59},
  pages   = {1--35},
  year    = {2016}
}

@article{terver2026drives,
  title   = {What Drives Success in Physical Planning with Joint-Embedding
             Predictive World Models?},
  author  = {Terver, Basile and Yang, Tsung-Yen and Ponce, Jean and
             Bardes, Adrien and LeCun, Yann},
  journal = {Transactions on Machine Learning Research},
  year    = {2026},
  note    = {arXiv:2512.24497}
}

@article{zhou2024dino,
  title   = {{DINO-WM}: World Models on Pre-Trained Visual Features Enable
             Zero-Shot Planning},
  author  = {Zhou, Gaoyue and Pan, Hengkai and LeCun, Yann and Pinto, Lerrel},
  journal = {arXiv preprint arXiv:2411.04983},
  year    = {2024}
}

@article{chi2024diffusion,
  title   = {Diffusion Policy: Visuomotor Policy Learning via Action Diffusion},
  author  = {Chi, Cheng and Xu, Zhenjia and Feng, Siyuan and Cousineau, Eric
             and Du, Yilun and Burchfiel, Benjamin and Tedrake, Russ and
             Song, Shuran},
  journal = {The International Journal of Robotics Research},
  volume  = {44},
  number  = {10--11},
  pages   = {1684--1704},
  year    = {2024},
  doi     = {10.1177/02783649241273668}
}

@article{assran2025vjepa2,
  title   = {{V-JEPA 2}: Self-Supervised Video Models Enable Understanding,
             Prediction and Planning},
  author  = {Assran, Mido and Bardes, Adrien and Fan, David and Garrido,
             Quentin and Howes, Russell and Komeili, Mojtaba and Muckley,
             Matthew and Rizvi, Ammar and Roberts, Claire and Sinha, Koustuv
             and Zholus, Artem and Arnaud, Sergio and Gejji, Abha and Martin,
             Ada and Hogan, Francois Robert and Dugas, Daniel and Bojanowski,
             Piotr and Khalidov, Vasil and Labatut, Patrick and Massa,
             Francisco and Szafraniec, Marc and Krishnakumar, Kapil and Li,
             Yong and Ma, Xiaodong and Chandar, Sarath and Meier, Franziska
             and LeCun, Yann and Rabbat, Michael and Ballas, Nicolas},
  journal = {arXiv preprint arXiv:2506.09985},
  year    = {2025}
}

@inproceedings{assran2023ijepa,
  title     = {Self-Supervised Learning from Images with a Joint-Embedding
               Predictive Architecture},
  author    = {Assran, Mido and Duval, Quentin and Misra, Ishan and Bojanowski,
               Piotr and Vincent, Pascal and Rabbat, Michael and LeCun, Yann
               and Ballas, Nicolas},
  booktitle = {Proceedings of the IEEE/CVF Conference on Computer Vision and
               Pattern Recognition},
  pages     = {15619--15629},
  year      = {2023}
}

@article{bardes2024vjepa,
  title   = {Revisiting Feature Prediction for Learning Visual Representations
             from Video},
  author  = {Bardes, Adrien and Garrido, Quentin and Ponce, Jean and Chen,
             Xinlei and Rabbat, Michael and LeCun, Yann and Assran, Mido and
             Ballas, Nicolas},
  journal = {arXiv preprint arXiv:2404.08471},
  year    = {2024}
}

@article{maes2026leworldmodel,
  title   = {{LeWorldModel}: Stable End-to-End Joint-Embedding Predictive
             Architecture from Pixels},
  author  = {Maes, Luca and Lidec, Quentin Le and Scieur, Damien and LeCun,
             Yann and Balestriero, Randall},
  journal = {arXiv preprint arXiv:2603.19312},
  year    = {2026}
}

@article{sobal2025pldm,
  title   = {Learning from Reward-Free Offline Data: A Case for Planning with
             Latent Dynamics Models},
  author  = {Sobal, Vlad and Zhang, Wancong and Cho, Kyunghyun and
             Balestriero, Randall and Rudner, Tim G. J. and LeCun, Yann},
  journal = {arXiv preprint arXiv:2502.14819},
  year    = {2025}
}

@inproceedings{ye2025lapa,
  title     = {Latent Action Pretraining from Videos},
  author    = {Ye, Seonghyeon and Jang, Joel and Jeon, Byeongguk and Joo,
               Sejune and Yang, Jianwei and Peng, Baolin and Mandlekar, Ajay
               and Tan, Reuben and Chao, Yu-Wei and Lin, Bill Yuchen and
               Liden, Lars and Lee, Kimin and Gao, Jianfeng and Zettlemoyer,
               Luke and Fox, Dieter and Seo, Minjoon},
  booktitle = {International Conference on Learning Representations},
  year      = {2025},
  note      = {arXiv:2410.11758}
}

@article{wang2025univla,
  title   = {Unified Vision-Language-Action Model},
  author  = {Wang, Yuqi and Li, Xinghang and Wang, Wenxuan and Zhang, Junbo
             and Li, Yingyan and Chen, Yuntao and Wang, Xinlong and Zhang,
             Zhaoxiang},
  journal = {arXiv preprint arXiv:2506.19850},
  year    = {2025}
}

@inproceedings{hafner2019dream,
  title     = {Dream to Control: Learning Behaviors by Latent Imagination},
  author    = {Hafner, Danijar and Lillicrap, Timothy and Ba, Jimmy and
               Norouzi, Mohammad},
  booktitle = {International Conference on Learning Representations},
  year      = {2020}
}

@article{hafner2023dreamerv3,
  title   = {Mastering Diverse Domains through World Models},
  author  = {Hafner, Danijar and Pasukonis, Jurgis and Ba, Jimmy and
             Lillicrap, Timothy},
  journal = {arXiv preprint arXiv:2301.04104},
  year    = {2023}
}

@article{oquab2024dinov2,
  title   = {{DINOv2}: Learning Robust Visual Features without Supervision},
  author  = {Oquab, Maxime and Darcet, Timoth{\'e}e and Moutakanni, Th{\'e}o
             and Vo, Huy V. and Szafraniec, Marc and Khalidov, Vasil and
             Fernandez, Pierre and Haziza, Daniel and Massa, Francisco and
             El-Nouby, Alaaeldin and Assran, Mahmoud and Ballas, Nicolas and
             Galuba, Wojciech and Howes, Russell and Huang, Po-Yao and Li,
             Shang-Wen and Misra, Ishan and Rabbat, Michael and Sharma, Vasu
             and Synnaeve, Gabriel and Xu, Hu and J{\'e}gou, Herv{\'e} and
             Mairal, Julien and Labatut, Patrick and Joulin, Armand and
             Bojanowski, Piotr},
  journal = {Transactions on Machine Learning Research},
  year    = {2024}
}

@inproceedings{bengio2015scheduled,
  title     = {Scheduled Sampling for Sequence Prediction with Recurrent
               Neural Networks},
  author    = {Bengio, Samy and Vinyals, Oriol and Jaitly, Navdeep and
               Shazeer, Noam},
  booktitle = {Advances in Neural Information Processing Systems},
  volume    = {28},
  year      = {2015}
}

@inproceedings{talvitie2017selfcorrecting,
  title     = {Self-Correcting Models for Model-Based Reinforcement Learning},
  author    = {Talvitie, Erik},
  booktitle = {Proceedings of the Thirty-First AAAI Conference on Artificial
               Intelligence},
  pages     = {2597--2603},
  year      = {2017},
  note      = {arXiv:1612.06018}
}

@article{parthasarathy2025closing,
  title   = {Closing the Train-Test Gap in World Models for Gradient-Based
             Planning},
  author  = {Parthasarathy, Arjun and Kalra, Nimit and Agrawal, Rohun and
             LeCun, Yann and Bounou, Oumayma and Izmailov, Pavel and
             Goldblum, Micah},
  journal = {arXiv preprint arXiv:2512.09929},
  year    = {2025}
}

@article{sun2026vggtworld,
  title   = {{VGGT-World}: Transforming {VGGT} into an Autoregressive Geometry
             World Model},
  author  = {Sun, Xiangyu and Wang, Shijie and Zhang, Fengyi and Liu, Lin and
             Jia, Caiyan and Song, Ziying and Huang, Zi and Luo, Yadan},
  journal = {arXiv preprint arXiv:2603.12655},
  year    = {2026}
}

@inproceedings{yu2020metaworld,
  title     = {Meta-World: A Benchmark and Evaluation for Multi-Task and
               Meta Reinforcement Learning},
  author    = {Yu, Tianhe and Quillen, Deirdre and He, Zhanpeng and
               Julian, Ryan and Hausman, Karol and Finn, Chelsea and
               Levine, Sergey},
  booktitle = {Conference on Robot Learning},
  year      = {2020}
}
\end{document}